\documentclass{article}
\usepackage[utf8]{inputenc}
\usepackage[T1]{fontenc}
\usepackage{amsmath}
\usepackage{amsfonts}
\usepackage{amsthm}
\usepackage{amssymb}
\usepackage{graphicx}
\usepackage[colorinlistoftodos]{todonotes}
\usepackage[most]{tcolorbox}
\usepackage{algorithm}
\usepackage[noend]{algpseudocode}

\usepackage[normalem]{ulem}
\usepackage{caption}
\usepackage{subcaption}
\usepackage{multirow}
\newcommand{\Delete}[1]{}
\graphicspath{{./images/}}

\usepackage{booktabs}
\usepackage{tabularx}
\usepackage{array}
\usepackage{tikz}
\usetikzlibrary{arrows.meta}
\newcolumntype{Y}{>{\centering\arraybackslash}X}
\usepackage[colorlinks=true, allcolors=blue]{hyperref}

\newlength{\rightside}
\usepackage[header,title,page,toc]{appendix}
\usepackage{listings}
\title{ORPilot 0.2: Improving Modeling Reliability through Solution Validation
and Retrieval Augmented Generation for Intermediate Representation}
\author{Guangrui Xie \thanks{Corresponding author: guanx92@vt.edu}}

\begin{document}
\maketitle

\begin{abstract}

This paper presents ORPilot 0.2, which extends ORPilot (an open-source agentic AI system for operations research modeling) with executable solution validation and retrieval augmented generation (RAG) for intermediate representation (IR) components, in order to improve the modeling reliability of ORPilot. The solution validation component involves an LLM agent that writes a Python program for validation purpose after a successful solve. The Python program recomputes the objective and constraint values purely based on the problem specification to check whether the obtained objective value and constraints hold true. The obtained optimal solution will be rejected if any discrepancies are found, and the feedback is fed into the code generation agent of ORPilot to regenerate the modeling code for correction. The RAG for IR component retrieves pre-written IR generation examples to guide the IR generation agent for writing more accurate IRs. It ranks reference problems using a reciprocal rank fusion score combining keyword matches, embedding similarity, and shared modeling patterns. The top three problem examples and their IRs are added to the prompt fed into the IR generation agent to improve IR generation accuracy. The effectiveness of the solution validation and RAG for IR components were tested on three benchmarks -- IndustryOR, NL4OPT and NLP4LP. The experimental results have shown that the solution validation and RAG for IR components improved the solution accuracy and IR generation accuracy in sacrifice of increased runtime and token cost.

\end{abstract}

\noindent\textbf{Keywords:} Large Language Models, Artificial Intelligence, AI Agent, Operations Research, Solution Validation, Retrieval Augmented Generation

\noindent\textbf{Code:} \url{https://github.com/GuangruiXieVT/ORPilot}

\section{Introduction}\label{sec:introduction}

There has been a growing body of research recently exploring how large language models (LLMs) can support operations research (OR) modeling. ORPilot \cite{Xie2026} is one of the research efforts that first established a framework that mimics how a human OR consultant would work with clients to turn a real-world business problem into a solvable optimization model. Its core components include conversational problem elicitation, separate data collection, parameter derivation from raw tables, and a solver-agnostic intermediate representation (IR) framework. Execution feedback support repairs when generated code failed or the solver reported an unsuccessful outcome. The original paper \cite{Xie2026} identified a few research directions to further improve ORPilot. The work presented in this paper develops two major research directions identified by the original ORPilot paper \cite{Xie2026} into implemented components, resulting in ORPilot 0.2.

The first component is a solution validation agent between solver code execution and the reporter agent. After the solver code execution step, if an optimal solution is obtained, the solution validation agent generates a Python program that tries to recompute the objective value and checks whether the constraints hold true given the current optimal solution. The Python program is written by an LLM and purely based on the natural language problem description, without looking at the artifacts that the other agents have produced. Upon finding any discrepancy between the computed objective value and the claimed objective value given by the optimal solution or finding any violated constraints, the current optimal solution is rejected and an error message is fed back to the code generation agent to regenerate the solver code for correction. This can reveal semantic errors that the code generation agent may have made, such as charging a one-time facility opening cost repeatedly in every period in a supply chain optimization model. 

The second component aims to improve the accuracy of the IR generation process of ORPilot. IR is a core concept proposed by ORPilot, which is a JSON formatted artifact that encodes the model formulation using a pre-defined standard. ORPilot also includes a deterministic IR compiler that is able to convert IR into solver code, so that users can reproduce the solver code and the solution of a successfully solved optimization problem without calling an LLM again. The IR generation step is completed by an LLM-based agent, which is prone to errors. Retrieval augmented generation (RAG) is introduced to help the LLM write more accurate IRs as it refers to the top ranked reference problem-IR pairs given by the RAG system for IR generation. 

The effectiveness of these two components were tested across three public academic benchmarks - IndustryOR \cite{Huang2025}, NL4OPT \cite{Ramamonjison2023} and NLP4LP \cite{AhmadiTeshnizi2023,AhmadiTeshnizi2024,AhmadiTeshnizi2025}. The experimental results have shown that solution validation improved the solution accuracy across all tested LLMs on IndustryOR, with mixed effects on NL4OPT and NLP4LP. RAG improved the quality of IR generation on all three benchmarks in terms of the percentage of times the generated IR can reproduce the optimal solution accurately. However, both components increased the runtime and token cost in exchange for accuracy gains.

The remainder of this paper is organized as follows. Section \ref{sec:literature} surveys related work. Section \ref{sec:overview} presents an overview of the original ORPilot pipeline and discusses how the solution validation and RAG for IR components fit into the pipeline. A discussion on the technical details of each component is also provided in this section. Section \ref{sec:results} presents the numerical results on the experiments that were conducted to verify the effectiveness of these two components. Finally, section \ref{sec:conclusions} concludes the paper with some
discussions on the experimental results and future improvements.

\section{Related Work}\label{sec:literature}

\subsection{Automated Optimization Modeling}

Research on automated optimization modeling covers the extraction of problem requirements, the generation of mathematical formulations, and the implementation of solver code. The NL4OPT competition \cite{Ramamonjison2023} separates the task into identifying optimization entities in natural language and constructing a structured representation of the formulation. ORLM \cite{Huang2025} develops a framework for synthesizing training data and training LLMs for optimization modeling. It also introduces IndustryOR benchmark to evaluate performance on industrial optimization problems.

Agent-based systems organize modeling into interacting steps. OptiMUS \cite{AhmadiTeshnizi2023,AhmadiTeshnizi2024,AhmadiTeshnizi2025} uses a modular workflow to formulate models, generate and debug code, and evaluate solutions. OR-LLM-Agent \cite{Zhang2025} assigns mathematical modeling, code generation, and debugging to specialized agents. ORPilot \cite{Xie2026} supports conversational problem elicitation, separate data collection, parameter derivation, and a solver-agnostic IR with deterministic compilation. ORPilot 0.2 proposed in this paper extends that pipeline with feedback from executable solution validation and reference examples for IR generation.

\subsection{Checking Model Formulations and Returned Solutions}

Evaluating an automatically generated model requires evidence about how it represents the original problem. A solver status describes the outcome for the formulation it receives, while requirements such as one-time charges and logical production rules must be interpreted from the problem specification. Systems that use model evaluation and debugging, including OptiMUS \cite{AhmadiTeshnizi2023,AhmadiTeshnizi2024,AhmadiTeshnizi2025} and OR-LLM-Agent  \cite{Zhang2025}, demonstrate the importance of feedback during automated modeling.

EquivaMap \cite{Zhai2025} examines formulation equivalence by using LLMs to discover mappings between decision variables and verifying properties of the mapped solutions. ORPilot 0.2 evaluates a returned candidate through an executable arithmetic checker. The checker derives objective calculations and selected feasibility checks from the problem specification, then applies them to the input data and solution values. Its feedback supports revision after a feasible or optimal solve. 

\subsection{Retrieval for Optimization Modeling}

Retrieval augmented generation conditions a language model on information obtained from an external collection \cite{Lewis2021}. In optimization modeling, MAG-RAG \cite{Pan2025} combines a multi-agent workflow with graph-based retrieval of modeling knowledge for sensor array signal processing problems. This work demonstrates how retrieved domain knowledge can support the construction of optimization models.

ORPilot 0.2 retrieves problem--IR examples for use in a solver-agnostic JSON representation. The retrieved IR provides an executable example of how to express features such as temporal balances, initialization, and binary activation links. Its retriever combines BM25 keyword matching \cite{Robertson2009}, embedding similarity, and overlap between standardized modeling-pattern tags. Reciprocal rank fusion combines the resulting rankings \cite{Cormack2009}. The experiments in Section \ref{sec:rag-ablation} examine whether this reference material improves the ability of generated IRs to reproduce a first-pass objective after deterministic compilation.

\section{ORPilot 0.2 Pipeline}\label{sec:overview}

\begin{figure}[h]
	\centering%
	{\includegraphics[width=15cm]{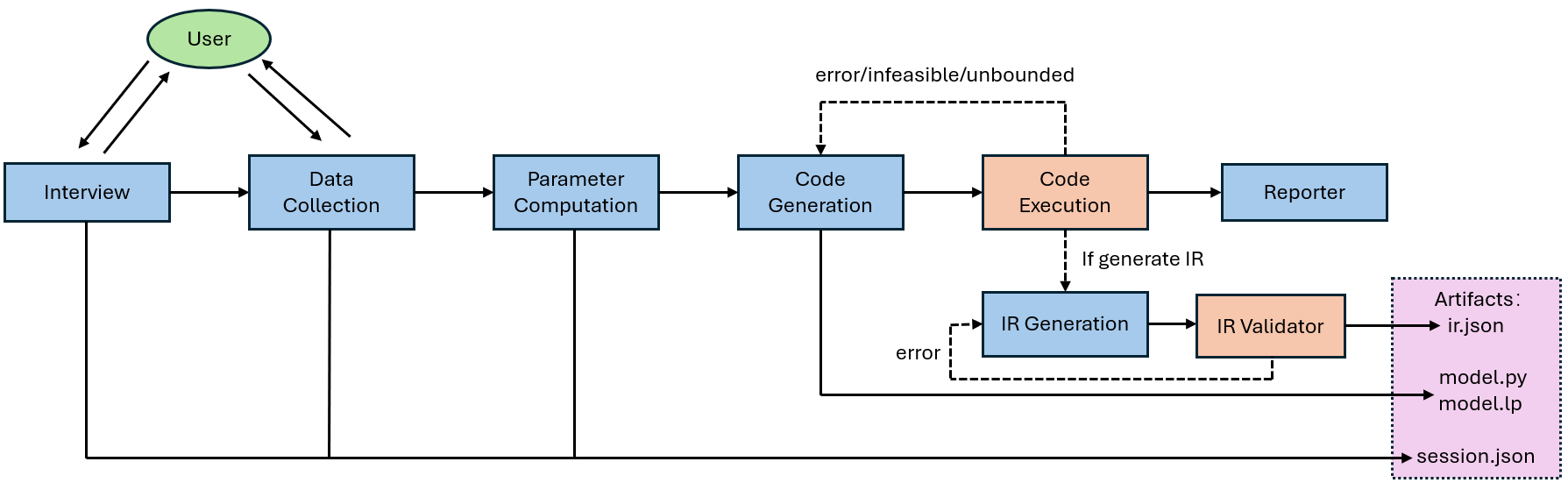}}
	\caption{ORPilot standard pipeline. Blue indicates an LLM-involved step, while orange indicates a deterministic step. Double arrows in opposite directions indicate the interactive nature of this step. Solid arrows represent unconditional transitions between steps, while dashed arrows represent conditional transitions between steps.}
	\label{fig:pipeline}
\end{figure}

The original ORPilot pipeline was designed as a LangGraph state machine \cite{langgraph2024}. Each pipeline step is an independently testable node. The standard pipeline of ORPilot is illustrated in Figure
\ref{fig:pipeline}. Detailed explanations on each pipeline step can be found in the original ORPilot paper \cite{Xie2026}.

One potential flaw of the original ORPilot pipeline identified by \cite{Xie2026} is that a solution validation step is missing after an optimal solution is obtained. The pipeline presented in Figure \ref{fig:pipeline} enters a feedback loop  for code repairs when the code execution step returns an error or infeasible or unbounded solution. However, when the code execution step returns an optimal solution, the pipeline always accepts that solution and proceeds to the reporter agent. It implicitly assumes that when the code execution step returns an optimal solution, it is always the correct solution to the problem, which is not true considering modeling errors LLMs can make. For example, the code generation agent may have formulated an optimization model where a one-time facility opening cost is charged multiple times when it's supposed to be charged only once. This optimization model could still produce an optimal solution, but the obtained optimal solution is based on a wrong cost assumption and not a correct solution to the problem we aim to solve. In cases where the code generation agent make modeling errors, the pipeline should be able to reject the obtained solution and provide feedback to the code generation agent for code repairs. To address this concern, a solution validation agent is added to the ORPilot 0.2 pipeline to prevent solutions with modeling errors from passing through the code execution step without any corrections. 

Another potential improvement on the ORPilot pipeline identified by \cite{Xie2026} is that a RAG system can be incorporated to enhance the quality of the IR written by the IR generation agent. It's widely known that LLMs are prone to hallucinations even with clearly instructed prompts. In the original ORPilot pipeline, although the IR generation agent is given carefully crafted prompts and guardrailed by an IR validator, poorly written IRs can still be produced as a result of hallucinations. RAG has been found as a highly effective method to mitigate hallucinations and improve the accuracy of the contents generated by LLMs. Hence, the integration of a RAG system is expected to improve the success rate in writing IRs and make it more reliable to reproduce the solution without calling LLMs. 

\begin{figure}[h]
	\centering%
	{\includegraphics[width=15cm]{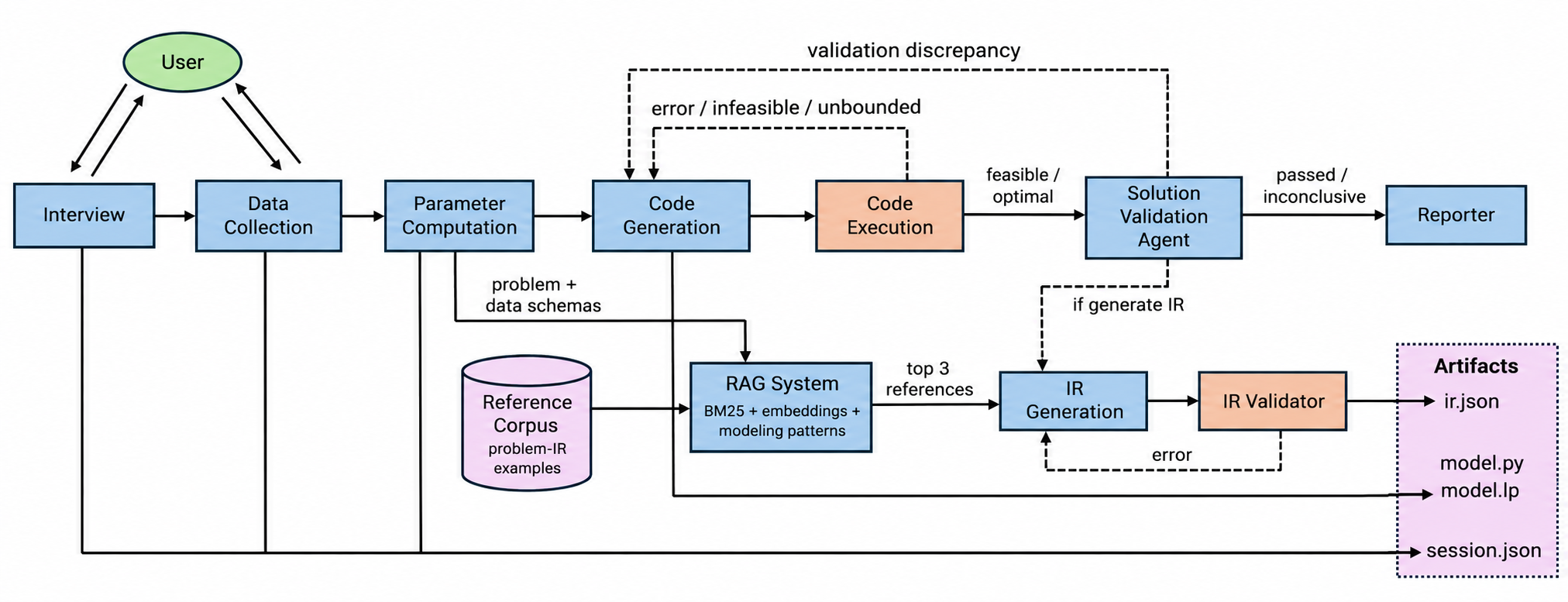}}
	\caption{ORPilot 0.2 standard pipeline. Blue indicates an LLM-involved step, while orange indicates a deterministic step. Double arrows in opposite directions indicate the interactive nature of this step. Solid arrows represent unconditional transitions between steps, while dashed arrows represent conditional transitions between steps.}
	\label{fig:pipeline2}
\end{figure}

The resulting ORPilot 0.2 pipeline with the two aforementioned components is presented in Figure \ref{fig:pipeline2}. As described above, ORPilot 0.2 adds a solution validation agent after code execution to check the returned solution on feasibility/optimality and send feedback to code generation for correction when discrepancies are found. It also adds a RAG system that supplies relevant problem-IR examples to guide IR generation. Subsections \ref{sec:solution_validation} and \ref{sec:rag} provide discussions on technical details of each component.

\subsection{Solution Validation Agent}
\label{sec:solution_validation}

The job of the solution validation agent is to write and execute a Python program to conduct two types of verifications on the solution returned by the code execution step: objective verification and constraint verification. It is important that the solution validation agent is an independent LLM-based validator that only has access to the problem specification (natural language problem description and input data) and has no access to the solver code generated by the code generation agent, since allowing the access to the solver code could mislead the solution validation agent into accepting incorrect solutions.

For objective verification, the agent writes Python code to compute the objective value $z_\mathrm{check}$ purely based on the returned solution and problem specification. It then compares $z_\mathrm{check}$ with the reported objective value $z$ and calculates the relative discrepancy:

\begin{equation}
\delta_{\mathrm{obj}}
  = \frac{\left|z_{\mathrm{check}}-z\right|}{|z|},
  \qquad z\neq 0.
\label{eq:objective-discrepancy}
\end{equation}

If the calculated discrepancy is less than 0.01, the solution validation agent concludes that no issue was detected for objective verification. Otherwise, the solution validation agent records the discrepancy and generates a message indicating the objective disagreement to be sent back to the code generation agent later for feedback. In cases where the reported objective value $z$ is 0, it uses an absolute discrepancy of 0.0001 as the threshold to determine whether a feedback message should be sent to to code generation agent for code repairs.

After objective verification, the solution validation agent continues with constraint verification. Objective agreement is useful but insufficient evidence of a correct formulation. Missing constraints can alter the optimum without causing objective arithmetic to disagree with the returned solution. The aim of constraint verification is to check whether the solution returned by the code execution step indeed satisfies the constraints stated in the problem specification. Due to the fact that there may be an extremely large number of constraints for a large OR model, it would be nearly impossible to check every constraint in the problem. Hence, the prompt of the solution validation agent only requests checks of the first three index combinations per constraint type for computational efficiency, using feasibility tolerance \(10^{-4}\). Left- and right-hand sides are calculated from input and solution records, and detected violations are reported. This limits the requested checks while preserving interpretable diagnostics. This is deterministic prefix sampling, not a complete feasibility audit or statistical sample. Violations elsewhere can remain undetected. Coverage also depends on the Python program recognizing every requirement. A pass means that the generated checks found no discrepancy in the sampled constraints. It does not certify every business constraint or prove optimality for the intended problem. A solution from an overly restrictive formulation may satisfy all checks while remaining suboptimal for the intended formulation. 

Detected objective and constraint discrepancies populate a structured error context, which is sent back to the code generation agent to request model revisions. The checker runs in a temporary working directory in a Python subprocess with a 60-second timeout. Execution errors or missing parseable output are returned to the LLM. Three script-generation attempts are permitted in total. Exhaustion produces an inconclusive outcome and increments a counter while allowing progression towards the reporter agent. Temporary files and a timeout provide execution control. This implementation should not be characterized as a security sandbox.

\subsection{Retrieval Augmented IR Generation}\label{sec:rag}

ORPilot 0.2 retrieves worked examples to help the LLM encode an optimization model into its JSON-formatted intermediate representation (IR). Each example pairs a problem description with a reference IR. To find relevant examples, ORPilot 0.2 represents the new problem as a text query describing the problem and a set of tags describing its modeling patterns. The text supports keyword and embedding comparisons, while the tags help find examples that share a mathematical structure. Once ORPilot 0.2 selects the references, it adds their problem descriptions and IRs to the prompt of the IR generation agent.

\subsubsection{Reference Corpus and Query}

The index used in ORPilot 0.2 contains 141 examples covering assignment, transportation, inventory, production, scheduling, routing, facility location and other problem families. Each entry stores the problem specification, its reference IR, data schema metadata, and annotated modeling pattern tags. The searchable text combines the title, description, objective, decision variables, parameters, constraint descriptions, and annotated modeling pattern tags. The index also stores a vector representation of that text, called an embedding, computed with OpenAI's \texttt{text-embedding-3-small} model.

For a new problem, ORPilot 0.2 assembles the text query from the available fields of its problem specification obtained from the interview agent, including the objective direction, objective description, and descriptions of the variables, parameters, and constraints. For instance, an inventory planning query might describe an objective of minimizing production and holding costs, identify the quantities produced and stored each month, and specify that each month's ending inventory becomes the next month's starting inventory. In a running workflow, the problem specification comes from memory. When generating an IR from a saved run, ORPilot 0.2 restores it from the saved artifact \texttt{session.json} and then assembles the text query from its fields.

\subsubsection{Identifying Modeling Patterns}

A modeling pattern describes a recurring feature of an optimization formulation. In the inventory example, a balance equation accounts for the inventory carried in, the quantity produced, and the demand met during each month. The dependence on the previous month's inventory gives rise to a \emph{temporal lag}, and a separate equation for the starting inventory gives rise to an \emph{init constraint}. A reservoir scheduling problem can require the same two features and a \emph{balance constraint} that accounts for water inflow and release. The modeling pattern tags capture what these problems have in common across their different application domains.

ORPilot 0.2 asks an LLM to select applicable tags from a fixed vocabulary of 30 patterns. The classifier sees the problem specification and, when available, a summary of the CSV files with their column names and row counts. For example, a table with columns for origins and destinations and relatively few rows can suggest that only some routes are valid. ORPilot 0.2 discards labels outside the vocabulary and uses rules based on regular expressions if the classifier fails. The resulting query tags can be compared with the annotated tags stored for the reference examples.

\subsubsection{Ranking and Selecting References}

ORPilot 0.2 creates up to three rankings of the corpus. Each ranking measures a different aspect of similarity.

\begin{enumerate}
\item \textbf{Keyword matching.} BM25 scores each reference's indexed text using the terms that occur in the query. It gives more weight to distinctive terms and adjusts for document length, using \(k_1=1.5\) and \(b=0.75\). ORPilot 0.2 expands the query with selected synonyms before scoring, so a query about a \emph{warehouse} can also match a reference that uses the term \emph{distribution center}.

\item \textbf{Embedding similarity.} When ORPilot 0.2 has access to the embedding model and the index contains reference embeddings, it embeds the original query text and compares it with each stored reference embedding using cosine similarity. This helps find descriptions that express related ideas in different words. For example, \emph{carry stock into the next month} and \emph{retain unsold units for the following planning period} describe the same kind of relationship.

\item \textbf{Modeling pattern overlap.} When the query has at least two recognized tags and the index contains tagged references, ORPilot 0.2 ranks references by how closely their tag sets match the query. For query tags \(P_q\) and reference tags \(P_e\), Jaccard similarity counts the shared tags and divides by the total number of distinct tags across both sets.
\begin{equation}
J(P_q,P_e) = \frac{|P_q\cap P_e|}{|P_q\cup P_e|}.
\label{eq:jaccard}
\end{equation}
For example, suppose the inventory query has three tags: \emph{balance constraint}, \emph{temporal lag}, and \emph{init constraint}. A reservoir reference with exactly those three tags scores \(3/3=1\). A reference tagged only with \emph{balance constraint} scores \(1/3\). Requiring at least two query tags limits the influence of a single common pattern. This ranking uses modeling pattern tags, so general model attributes such as objective direction are excluded from the overlap calculation.
\end{enumerate}

ORPilot 0.2 combines the available rankings using reciprocal rank fusion \cite{Cormack2009}. For each reference, ORPilot 0.2 adds one contribution from each ranking, with higher positions receiving larger contributions.
\begin{equation}
\operatorname{score}(e)
  = \sum_{c\in\mathcal{C}_{\mathrm{active}}}
    \frac{1}{60+\operatorname{rank}_c(e)},
\label{eq:rrf}
\end{equation}
where \(\mathcal{C}_{\mathrm{active}}\) is the set of rankings available for the query and \(\operatorname{rank}_c(e)\) is reference \(e\)'s position in ranking \(c\), starting at one. For example, a reference that ranks second in keyword matching, fifth in embedding similarity, and first in pattern overlap scores \(1/62+1/65+1/61\approx 0.04791\). Using rank positions lets ORPilot 0.2 combine the three methods on a common scale. It selects the three references with the highest combined scores by default.

\subsubsection{Using References to Generate the IR}

ORPilot 0.2 adds each selected problem description and its JSON-formatted IR to the initial prompt of the IR generation agent. The examples show how a modeling pattern is encoded. In the inventory example, a reference can show the LLM how to refer to the preceding period in a balance constraint and how to handle the first period separately. The LLM applies that structure to the current problem's sets, variables, and data when the problem specification calls for it. ORPilot 0.2 checks the submitted IR against its JSON schema and checks internal consistency, including hardcoded index labels when set information is available.


\section{Numerical Experiments}\label{sec:results}

This section presents the numerical results of the experiments conducted to verify the effectiveness of the solution validation and RAG for IR components introduced into ORPilot 0.2. Each subsection provides a detailed discussion on the experimental results for each component.

\subsection{Solution Validation}
Experiments on solution validation were conducted on three widely used benchmarks for evaluating LLM-for-OR tools: IndustryOR, LP4OPT and NLP4LP. The solving accuracy (SA) and average solving time (AST) metrics were obtained for ORPilot 0.2 with and without the solution validation agent on all three benchmarks using PuLP solver. Various top LLMs including \texttt{deepseek\_flash}, \texttt{gpt\_6\_luna} and \texttt{claude\_sonnet-5-5} were tested with ORPilot 0.2. 

\begin{table}[htbp]

\centering

\caption{Comparison between ORPilot 0.2 with solution validation and without solution validation on IndustryOR benchmark}

\label{tab:industryor}

\small

\renewcommand{\arraystretch}{1.25}

\setlength{\tabcolsep}{4pt}

\begin{tabularx}{\textwidth}{@{}p{0.22\linewidth}*{5}{Y}@{}}

\toprule

\textbf{LLM} & \textbf{SA without Solution Validation} & \textbf{SA with Solution Validation} & \textbf{AST without Solution Validation} & \textbf{AST with Solution Validation} \\

\midrule

\texttt{deepseek\_flash} & 80/100 (80\%) & 87/100 (87\%)  & 102.68s & 144.49s \\

\texttt{gpt\_6\_luna} & 83/100 (83\%) & 85/100 (85\%) & 40.96s & 60.59s \\

\texttt{claude\_sonnet-5-5} & 82/100 (82\%) & 84/100 (84\%)  & 22.34s & 35.78s \\

\bottomrule

\end{tabularx}

\end{table}

Table \ref{tab:industryor} shows a comparison of the SA and AST metrics obtained for ORPilot 0.2 with and without solution validation on IndustryOR benchmark. A notable observation is that the SA metric was improved by solution validation with a sacrifice of increased AST metric, regardless of the choice of LLM. However, for superior LLMs (e.g., \texttt{gpt\_6\_luna} and \texttt{claude\_sonnet-5-5}), the magnitude of SA improvement is much smaller than \texttt{deepseek\_flash}, which indicates the incorporation of the solution validation agent brings most benefits when the capability of the selected LLM is limited.

Within-run diagnostics on \texttt{deepseek\_flash} runs revealed how the solution validation agent could help improve the SA metric. Take two test cases for example. In IndustryOR case 020, the initial model formulation generated without solution validation ignored a production rule, which says ``the toy manufacturer must produce building blocks whenever it produces model car''. Therefore, the initial model formulation produced a plan that makes 120 model cars and no building blocks, which earns more money, but violates that production rule. The solution validation agent caught this error and revised the formulation to follow the production rule. The obtained new solution gave an objective value that matched the correct answer. In IndustryOR case 057, the paper mill must cut standard rolls to meet three orders with different lengths while minimizing waste. The initial model formulation without solution validation treated each order length as a lower bound, allowing overproduction. Hence, the solution gave a much lower objective value (representing waste) than the correct answer. The solution validation agent revised the model formulation to ensure each order length must be met exactly with no excessive amount, which finally gave a solution that matched the correct answer.

\begin{table}[htbp]
\centering
\caption{Comparison between ORPilot 0.2 with solution validation and without solution validation on NL4OPT and NLP4LP benchmarks}
\label{tab:textbook}
\small
\renewcommand{\arraystretch}{1.25}
\setlength{\tabcolsep}{4pt}
\begin{tabularx}{\textwidth}{@{}p{0.08\linewidth}p{0.21\linewidth}*{5}{Y}@{}}
\toprule
\textbf{} & \textbf{LLM} & \textbf{SA without Solution Validation} & \textbf{SA with Solution Validation}  & \textbf{AST without Solution Validation} & \textbf{AST with Solution Validation} \\
\midrule
NL4OPT & \texttt{deepseek\_flash} & 171/231 (74.0\%) & 174/231 (75.3\%) &  20.60s & 41.96s \\
NL4OPT & \texttt{gpt\_6\_luna} & 187/231 (81.0\%) & 186/231 (80.5\%)  & 25.60s & 54.30s \\
NL4OPT & \texttt{claude\_sonnet-5-5} & 181/231 (78.4\%) & 178/231 (77.1\%) &  13.27s & 21.95s \\
\midrule
NLP4LP & \texttt{deepseek\_flash} & 248/322 (77.0\%) & 253/322 (78.6\%) &  34.06s & 63.52s \\
NLP4LP & \texttt{gpt\_6\_luna} & 259/322 (80.4\%) & 254/322 (78.9\%)  & 28.96s & 46.84s \\
NLP4LP & \texttt{claude\_sonnet-5-5} & 261/322 (81.1\%) & 258/322 (80.1\%)  & 21.72s & 32.99s \\
\bottomrule
\end{tabularx}
\end{table}

Table \ref{tab:textbook} reports a comparison of the SA and AST metrics obtained for ORPilot 0.2 with and without solution validation on NL4OPT and NLP4LP benchmarks. Different from IndustryOR, the result do not show an improvement in SA metric universally across all the tested LLMs. For both NL4OPT and NLP4LP, the solution validation agent only brings benefits for \texttt{deepseek\_flash}. On the other hand, the AST metric still sees an increase across all benchmarks and LLMs. Since the IndustryOR benchmark is generally considered as a more difficult benchmark than NL4OPT and NLP4LP, the obtained results imply that the best occasion to use the solution validation agent is when an inferior LLM is used to solve a difficult problem. Otherwise, the solution validation agent might bring trouble rather than benefits to ORPilot.

\subsection{RAG for IR}
\label{sec:rag-ablation}
The experiments on RAG for IR were conducted on the same three benchmarks (i.e., IndustryOR, NL4OPT and NLP4LP) as well. The problems in all three benchmarks were first solved with ORPilot using direct code generation to produce a first-pass solution without generating any IR. The experiments include 100 IndustryOR test cases, 231 NL4Opt test cases, and 322 NLP4LP cases with reference objective values from the datasets on HuggingFace. All 653 first-pass solutions returned finite objective value. Then IR generation were performed with two different configurations for comparison: RAG-on and RAG-off. The RAG-on configuration retrieved reference problem--IR pairs, and the RAG-off configuration bypassed retrieval. Both configurations used the same IR validator. The generated IRs were then compiled and solved with PuLP solver to try to reproduce the solution for each problem. The solution validation agent was disabled in these experiments. Only \texttt{deepseek\_flash} was selected as the LLM being tested due to limitation of time and cost.

To assess the effectiveness of the RAG system, two metrics were analyzed and reported. The first metric focused on whether a generated IR could reproduce the first-pass solution. A generated IR is considered as being able to reproduce the objective value of the first-pass solution \(z_{\mathrm{first}}\) if its compiled model solves without a recorded error, returns a feasible or optimal status, and yields a finite objective \(z_{\mathrm{IR}}\) satisfying
\begin{equation}
  |z_{\mathrm{IR}}-z_{\mathrm{first}}|
  \leq \max\!\left(10^{-4},\,10^{-4}|z_{\mathrm{first}}|\right).
  \label{eq:ir-reproduction}
\end{equation}
Failures in generation, compilation, or solving do not count as successful reproductions. Moreover, since the objective values of the first-pass solutions and the reference objective values from HuggingFace datasets could differ, the second metric focused on whether the reproduced objective values matched the reference objective values from the HuggingFace datasets.

\begin{table}[htbp]
\centering
\caption{Comparison on the capability of reproducing objective values for generated IRs between RAG-on and RAG-off configurations. Changes in successful reproductions are are reported as percentage points (pp).}
\label{tab:rag-comparison}
\small
\renewcommand{\arraystretch}{1.18}
\setlength{\tabcolsep}{4pt}
\begin{tabularx}{\textwidth}{@{}l r *{6}{Y}@{}}
\toprule
 & & \multicolumn{3}{c}{\textbf{First-Pass Objective Reproduced}}
     & \multicolumn{3}{c}{\textbf{Reference Objective Matched}} \\
\cmidrule(lr){3-5}\cmidrule(lr){6-8}
\textbf{Benchmark} & \textbf{No. of Cases} & \textbf{RAG-Off} & \textbf{RAG-On} & \textbf{Change (pp)}
  & \textbf{First-Pass} & \textbf{RAG-Off} & \textbf{RAG-On} \\
\midrule
IndustryOR (easy)   & 39 & 34 (87.18\%) & 37 (94.87\%) & +7.69 & 33 & 28 & 31 \\
IndustryOR (medium) & 41 & 37 (90.24\%) & 38 (92.68\%) & +2.44 & 28 & 27 & 26 \\
IndustryOR (hard)   & 20 & 13 (65.00\%) & 15 (75.00\%) & +10.00 & 20 & 13 & 15 \\
IndustryOR (all) & 100 & 84 (84.00\%) & 90 (90.00\%) & +6.00 & 81 & 68 & 72 \\
NL4OPT & 231 & 216 (93.51\%) & 226 (97.84\%) & +4.33 & 174 & 166 & 173 \\
NLP4LP & 322 & 291 (90.37\%) & 304 (94.41\%) & +4.04 & 250 & 230 & 243 \\
\midrule
All cases & 653 & 591 (90.51\%) & 620 (94.95\%) & +4.44 & 505 & 464 & 488 \\
\bottomrule
\end{tabularx}
\end{table}

Table~\ref{tab:rag-comparison} shows the experimental results on the comparison between RAG-on and RAG-off configurations on all three benchmarks. A higher success rate for reproducing the first-pass objective has been seen with the RAG-on configuration across all benchmarks, which serves as a proof that the RAG system helps improve the quality of generated IRs by retrieving relevant previous successful IR generation examples. Moreover, in terms of the agreement with the reference objectives, the RAG-on configuration also shows a superior capability to the RAG-off configuration. Although the performance of RAG-on configuration slightly degrades on the medium IndustryOR stratum as compared to RAG-off, RAG-on still outperforms RAG-off on the overall IndustryOR dataset.

\begin{table}[htbp]
\centering
\caption{Comparison on average consumed runtime, input and output tokens for the IR generation phase between RAG-on and RAG-off configurations. Input and output tokens are reported in thousands.}
\label{tab:rag-cost}
\small
\renewcommand{\arraystretch}{1.18}
\setlength{\tabcolsep}{4pt}
\begin{tabularx}{\textwidth}{@{}l *{6}{Y}@{}}
\toprule
 & \multicolumn{2}{c}{\textbf{Average Runtime}} & \multicolumn{2}{c}{\textbf{Average Input Tokens (k)}}
 & \multicolumn{2}{c}{\textbf{Average Output Tokens (k)}} \\
\cmidrule(lr){2-3}\cmidrule(lr){4-5}\cmidrule(lr){6-7}
\textbf{Benchmark} & \textbf{RAG-Off} & \textbf{RAG-On} & \textbf{RAG-Off} & \textbf{RAG-On} & \textbf{RAG-Off} & \textbf{RAG-On} \\
\midrule
IndustryOR & 54.13s & 77.07s & 55.39k & 74.64k & 9.95k & 12.91k \\
NL4OPT & 10.14s & 19.58s & 24.07k & 34.51k & 1.97k & 3.06k \\
NLP4LP & 18.79s & 32.61s & 33.03k & 46.64k & 3.62k & 5.44k \\
\midrule
All cases & 21.14s & 34.81s & 33.28k & 46.64k & 4.01k & 5.74k \\
\bottomrule
\end{tabularx}
\end{table}

Table~\ref{tab:rag-cost} presents the average consumed runtime, input tokens and output tokens for the IR generation phase with RAG-on and RAG-off configurations. The results show a consistently increased runtime, input and output token usage with RAG turned on. As one can imagine, the introduction of the RAG system deteriorates the runtime and LLM cost in exchange for accuracy gains. 

\section{Conclusions and Discussions}\label{sec:conclusions}

This paper presents ORPilot 0.2, which extends the automated optimization modeling pipeline of ORPilot with executable solution validation and retrieval augmented IR generation components. Experimental results have shown general improvements on solving accuracy brought by solution validation and IR generation accuracy brought by the RAG system. Both components would incur increased runtime and token cost as an exchange for accuracy gains. Discussions on future research directions are as follows.

\subsection{Accuracy and Computational Cost}

The experimental results show that the benefits of solution validation depend on the benchmark and LLM configuration. Solution validation increased SA for all three tested LLMs on IndustryOR. On NL4OPT and NLP4LP, the gains for \texttt{deepseek\_flash} coexist with small declines for the other LLMs. AST increased in every experiment. These observations motivate studying when solution validation is most likely to help. The experiments conducted for this paper only cover a limited set of configurations and runs. Broader claims about which LLMs or problem types benefit most require repeated experiments with controlled initial candidates. Selective validation is one direction for reducing overhead. For example, the workflow could prioritize checks of explicit logical relationships or complex cost terms. 

RAG improved first-pass objective reproduction on all three benchmarks and increased reference-objective agreement in aggregate. It also increased IR generation time and token usage. The cost of retrieval includes pattern classification, query embedding, and the additional reference material processed by the IR generation agent. Future experiments could vary the number and length of references to assess how much of this overhead is needed to retain the observed gains.

\subsection{Coverage and Reliability of Solution Validation}

The current solution validation agent recomputes objective contributions and checks the first three index combinations per constraint type. Its effectiveness depends on the generated program recognizing the relevant requirements and implementing the checks correctly. A violation outside the selected indices may remain undetected. A feasible solution can also be suboptimal for the intended problem when the generated formulation imposes an unnecessary restriction. Arithmetic agreement and sampled feasibility checks provide limited evidence about such errors.

The code generation agent and the solution validation agent may use the same LLM and share an imperfect interpretation of the problem specification. Future experiments could assess whether using a different LLM for validation or adding deterministic checks for explicitly represented requirements reduces shared errors.

\subsection{Scope of the RAG for IR Experiments}

The RAG for IR experiments evaluate on-demand IR generation from a problem specification, data schemas, and working solver code. Both RGA-on and RAG-off configurations use the same first-pass solution and tables, which supports a paired comparison of retrieval in that setting. Generating an initial IR directly from the problem specification presents a different task because the agent must establish the formulation as well as encode it. Further experiments should evaluate retrieval in that pipeline and extend the comparison beyond \texttt{deepseek\_flash}.

The two reported IR metrics also require different interpretations. Reproducing the first-pass objective measures preservation of a result obtained by previous solves. Agreement with the reference objective measures performance against the benchmark answer. A first-pass solution can contain a modeling error, and different formulations can produce the same objective on one instance. Future assessment should review objectives and constraints and test the same formulation under several changes to the input data.

The combined RAG comparison leaves the contributions of keyword matching, embeddings, and modeling-pattern overlap unresolved. Channel ablations could evaluate these contributions while holding the model, query, corpus, and token budget fixed. The pattern classifier should also be evaluated against reviewed labels. Errors in those labels, broad pattern matches, or irrelevant reference details can affect which examples are selected and how they are applied. Reviewing corpus provenance and checking overlap with benchmark problems would strengthen the assessment of generalization.

\subsection{Evaluating Validation and Retrieval Together}

The experiments assess solution validation and RAG for IR in separate settings. A combined evaluation could compare four configurations with RAG and solution validation independently enabled or disabled. Each configuration should use the same problem specifications, data tables, solver settings, and LLM budgets. This would allow the study to examine whether RAG reduces the errors that reach solution validation and whether solution validation helps correct errors arising during IR generation.

Solution validation can be assessed more directly by saving an initial formulation and solution before checking. The same candidate can then be evaluated with validation feedback and an equal-budget revision control. Reviewed model variants containing errors such as repeated fixed costs, missing demand requirements, or reversed inequalities would support measurements of detection and correction. Initially correct candidates should be included to measure false alarms and harmful revisions. Saving the checker Python program, its output, and the formulations before and after revision would make the observed changes easier to attribute.

\bibliographystyle{IEEEtran}
\bibliography{reference}
\end{document}